\documentclass{article}

\usepackage{microtype}
\usepackage{graphicx}
\usepackage{subcaption}
\usepackage{booktabs}
\usepackage{float}
\usepackage{cuted}

\usepackage{hyperref}

\usepackage[preprint]{icml2026}

\usepackage{amsmath}
\usepackage{amssymb}
\usepackage{mathtools}
\usepackage{amsthm}

\usepackage[capitalize,noabbrev]{cleveref}

\usepackage{tcolorbox}
\usepackage{xparse}
\tcbuselibrary{skins}
\definecolor{insightblue}{HTML}{0047AB}
\newtcolorbox{insightbox}{%
  enhanced,
  colback=blue!3,
  colframe=insightblue,
  boxrule=0.8pt,
  arc=1pt,
  left=4pt,
  right=4pt,
  top=1pt,
  bottom=1pt,
  before skip=6pt,
  after skip=4pt,
}
\newcounter{finding}
\NewDocumentCommand{\finding}{m g}{%
  \begin{insightbox}%
  \refstepcounter{finding}\textbf{Finding \thefinding.} #1%
  \IfNoValueF{#2}{\par\vspace{6pt}\textit{Chosen.} #2}%
  \end{insightbox}}

\theoremstyle{plain}

\theoremstyle{definition}

\theoremstyle{remark}

\icmltitlerunning{Graph-Looped Transformer}

\begin{document}

\twocolumn[
  \icmltitle{Graph-Looped Transformer}

  \begin{icmlauthorlist}
    \icmlauthor{Michael K. Chen}{ucsd,qlabs}\unskip\kern-.16667em,
    \icmlauthor{Samip Dahal}{qlabs}\unskip\kern-.16667em,
    \icmlauthor{Akshay Vegesna}{qlabs}
  \end{icmlauthorlist}

  \icmlaffiliation{ucsd}{UC San Diego}
  \icmlaffiliation{qlabs}{Q Labs}

  \icmlcorrespondingauthor{Michael K. Chen}{mkc013@ucsd.edu}

  \icmlkeywords{Machine Learning}

  \vskip 0.3in
]

\printAffiliationsAndNotice{}

\begin{abstract}

The existing LM training stack, spanning model architectures, training algorithms, and scaling laws, assumes compute-optimality as the north star. However, we are approaching a data-constrained, compute-abundant regime in language model training. We posit that compute-optimal model designs are not necessarily the most ideal ones in the data-optimal regime. Inspired by prior works on improving residual connections and incorporating looping (or recurrent-depth), we propose Graph-Looped Transformers. Instead of stacking decoder blocks in a line, GLT arranges them in a complete graph: every block has a learned residual connection to every block, including itself. The same blocks and connections are reused for several cycles. On a fixed token budget and a matched parameter cap, GLT lowers validation loss at every size, by about 0.14 to 0.16 nats, and a 180M GLT scores below the 1.11B sequential baseline and below the recurrent-depth baseline at every size. These results suggest that an architecture suited to the data-optimal regime need not resemble the existing compute-optimal one. We present GLT as one such design, and as a reason to keep searching the space of possible architectures.\footnote{All code and data are available at \href{https://github.com/michaelchen-lab/graph-looped-transformers}{https://github.com/michaelchen-lab/graph-looped-transformers}}
\end{abstract}

\suppressfloats[t]
\begin{figure}[t]
  \centering
  \includegraphics[width=\columnwidth]{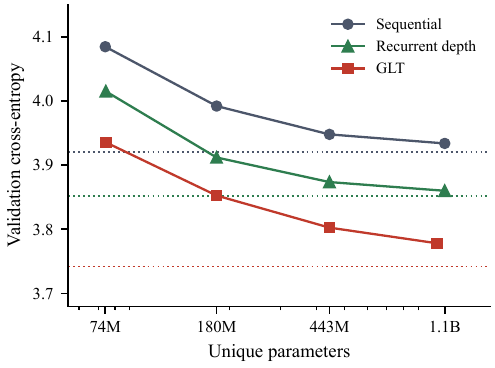}
  \caption{Validation cross-entropy against unique parameters. Circles are the sequential baseline. Filled squares are the selected GLT runs. Triangles are the recurrent-depth baseline at each cap, each trained for twelve recurrences. Dotted lines are the asymptotes of Equation~\eqref{eq:asymptote-fit}.}
  \label{fig:scaling}
\end{figure}

\begin{figure*}[t]
  \centering
  \includegraphics[width=0.7\textwidth]{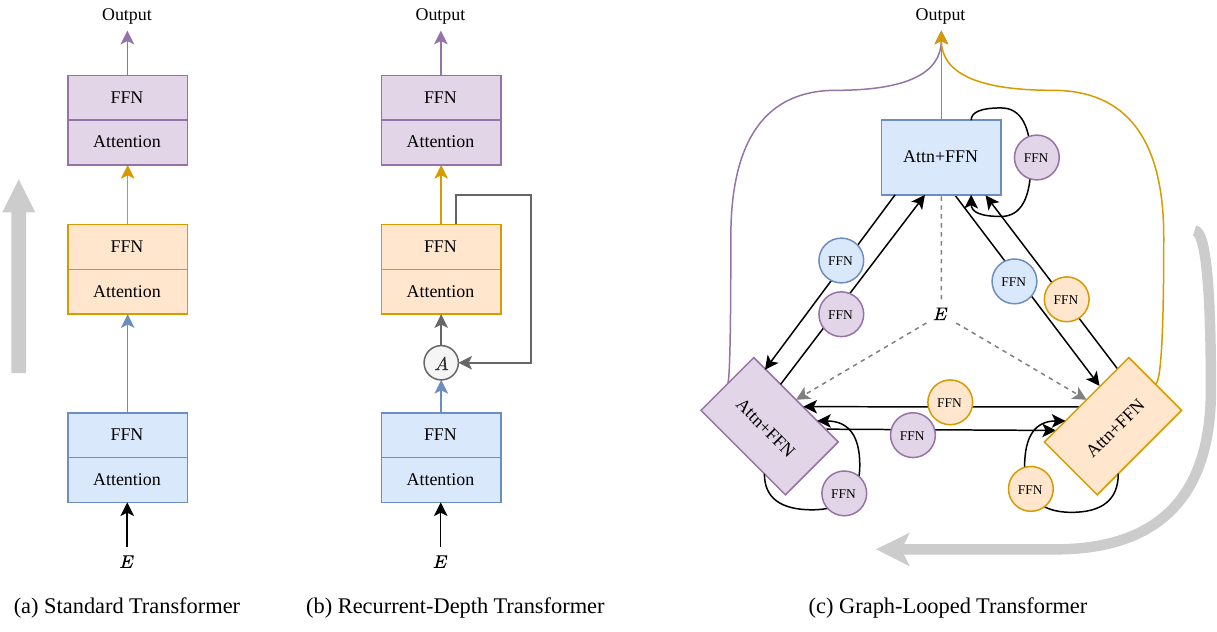}
  \caption{Standard Transformers and a Graph-Looped Transformer. \(E\) is the token embedding. The thick gray arrow is the order of the blocks: linear in the standard stack, circular in GLT. The drawing shows the blocks and the connections, and omits the mixer.}
  \label{fig:glt}
\end{figure*}

\section{Introduction}
\label{sec:intro}

We are approaching a data-constrained, compute-abundant regime in language model training. While global GPU computing capacity doubles every 7 months \cite{epoch2026aichipproduction}, publicly-available text data is expected to be exhausted as early as 2026 \cite{villalobos2024run}. However, the entire LM training stack, spanning model architectures, training algorithms, and scaling laws, assumes compute-optimality as the north star, i.e., the data-abundant, compute-constrained regime \cite{kaplan2020scaling, hoffmann2022empirical}. In particular, works on scaling laws prescribe compute-optimal recipes that are heavily influential on how frontier models are trained \cite{touvron2023llama, grattafiori2024llama}. Further, the canonical Transformer architecture has been incrementally refined over the years under a Chinchilla-optimal setting of 20 tokens per parameter. However, Chinchilla-optimal architectural tweaks may be harmful in a data-optimal setting. For example, Mixture-of-Experts increase model capacity, which helps at 20 tokens/parameter, but leads to overfitting for multi-epoch training \cite{jha2026data}.

In response, there has been a surge in interest in data-constrained pretraining. Several recent works developed prescriptive scaling laws, incorporating classical methods like multi-epoch training and weight decay that fell out of favor in the Chinchilla-era of model training \cite{baron2026improving, muennighoff2023scaling, kim2026pre, lovelace2026prescriptive, qin2026bridging}. Other works explore modifications to the training method and architecture, ranging from minor changes like test-time data augmentations \cite{chen2026demystifying} to abandoning autoregressive models in favor of diffusion models \cite{prabhudesai2026diffusion, ni2025diffusion}.

However, the search space for data-constrained pretraining is still largely unexplored; existing works have only scratched the surface of what is possible. In particular, prior works predominantly tweak the training method, e.g., the hyperparameters, objectives, and optimizers, while keeping the model architecture the same. Nothing guarantees that an architecture tuned for the compute-constrained regime remains optimal once data, rather than compute, is the scarce resource. This work, therefore, asks the question: what should the model architecture look like in the data-constrained regime?

A key source of inspiration is the NanoGPT Slowrun challenge \cite{slowrun_2026} (which is itself inspired by the Modded-NanoGPT challenge \cite{modded_nanogpt_2024}), where a wide range of ideas were explored for this regime. We make the following key observation: incorporating more residual paths generally leads to lower val loss on Slowrun. For example, replacing learned value-embedding tables with projections of the input stream cut the one-hour record from 3.376 to 3.349, and adding a U-Net of cross-depth skips cut it from 3.335 to 3.314. Several records on the speedrun leaderboard, which measures time to a fixed loss of 3.28, are also set by adding residual paths. Skip connections from the token embedding into every block, together with value skips, were part of the run that lowered the record from 10.8 to 8.2 minutes. Later additions include value embeddings \cite{zhou2025value}, which add a projection of the input embedding into the attention values, and MUDD connections \cite{xiao2025muddformer}, which mix earlier layers into both the residual stream and the attention values. We take this observation to its limit to imagine what a maximally connected architecture looks like, and how large the gains can be.

The second pillar of our work is recurrent-depth or looped Transformers \cite{dehghani2018universal}. Prior work emphasizes their smaller memory footprint and their use as test-time compute, and evaluates them in the compute-optimal regime, where models are matched by FLOPs. In that comparison, looped Transformers at best tie a depth-matched Transformer \cite{geiping2025scaling, saunshi2025reasoning, schwethelm2026much}. This is because when FLOPs are fixed, additional recurrences must be compensated with fewer parameters than the baseline. But the data-optimal setting can fully exploit the recurrences without sacrificing parameter count. This direction is nascent, but not new: Slowrun has set records by repeating the middle layers (or the recurrent block) several times. Chen et al.\ study the same 100M-token, multi-epoch regime and find that looping regularizes: the compute-optimal number of loops grows with scale, and a model that spends the extra compute on width instead needs 2.2× the compute to match the looped loss \cite{chen2026model}. These looped models follow compute-optimal designs \cite{geiping2025scaling}, and a loop chosen under a compute constraint need not remain the right one in the data-constrained regime. This work therefore reimagines what a data-optimal looped Transformer may look like.

We propose Graph-Looped Transformers (GLT), a novel model architecture that leverages the aforementioned ideas: maximizing residual connections and incorporating looped Transformers. A GLT is a causal language model whose depth is a small complete graph of decoder blocks, unrolled for several cycles (\cref{fig:glt}). The name describes that construction. "Graph" refers to the connectivity: each block is a node, and every ordered pair of nodes has its own residual edge. "Looped" refers to the reuse: those same nodes and edges run for several cycles, so additional cycles add compute while the parameter count stays fixed. GLT is not a looped Transformer with extra skips, and it is not a sequential stack with a denser residual pattern. A looped Transformer repeats one block along a chain. Hyper-connections \cite{zhu2025hyper} and MUDD connections \cite{xiao2025muddformer} keep the chain and run it once, mixing earlier layer outputs into each layer. A GLT gives every node its own block, puts a learned feed-forward on every edge, including the backward edges, and repeats the whole graph. 

In the data-constrained, infinite-compute regime \cite{kim2026pre}, on the same 30M tokens and under the same parameter cap, GLT lowers validation loss at every size on the ladder, by about 0.14 to 0.16 nats. The 1.05B model is 0.156 below the 1.11B sequential baseline, and a 180M GLT scores below the 1.11B sequential model and below the recurrent-depth baseline at every size. We conducted extensive ablations to test alternative implementations of every aspect of the proposed method, and to validate that each aspect improves validation loss.

We posit that a data-optimal model architecture will be different, perhaps even alien, compared to today's compute-optimal architectures. Using residual connections and looping as core inspirations, this work reimagines what such an architecture could look like. Our results serve as evidence that an 'alien' architecture can work in the data-optimal regime, and to encourage further exploration into model designs.

\section{Background}
\label{sec:related}

\textbf{Data-constrained pretraining.}
This paper trains in the regime of \citet{kim2026pre}, where the number of unique tokens is fixed and compute is free to grow through extra epochs and extra parameters. This stands in contrast with Chinchilla scaling laws, which assumes data can grow with compute, that places the best loss near 20 tokens per parameter, in a single epoch \cite{hoffmann2022empirical}. Once the unique text is used up, further tokens are repetitions, and a repeated token is worth less than a fresh one \cite{muennighoff2023scaling}. The cost of the repetition is overfitting, and it grows with model size. Lovelace et al.\ write validation loss as the Chinchilla terms plus a penalty that vanishes at one epoch and, for \(R > 1\) epochs, takes the form
\begin{equation}
P (R-1)^{\delta} \left(\frac{N}{U^{\gamma}}\right)^{\kappa},
\label{eq:overfit}
\end{equation}
where \(U\) is the number of unique tokens, \(N\) is the parameter count, and \(P, \delta, \gamma, \kappa\) are constants fit to runs \cite{lovelace2026prescriptive}. Adding epochs, increasing \(N\), or shrinking \(U\) each makes the penalty larger. Qin et al.\ fit a different repeated-data scaling law in the same regime \cite{qin2026bridging}.

Weight decay is the standard control on Equation~\eqref{eq:overfit}. Held fixed, the overfitting term that remains follows a power law in \(N\) \cite{lovelace2026prescriptive}. However, optimal hyperaparameters change as model size grows; each model size should be separately tuned \cite{kim2026pre}. Transferring the hyperparameters with scale, and spending further compute on an ensemble, lowers validation loss by more than 0.15 nats on 100M FineWeb tokens relative to those earlier recipes \cite{baron2026improving}. For every model in this paper, at each size, the learning-rate multiplier, the epoch count, the weight decay, and the batch size are chosen by the coordinate descent of \citet{kim2026pre}. The search and the kept values are in Section~\ref{sec:setup}.

\textbf{Regularization.} 
The core concern in data-constrained pretraining is overfitting. This is in sharp contrast to Chinchilla-optimal pretraining at 20 tokens per parameter, where overfitting is not observed at all. Overparameterization is more optimal with infinite compute, leading to tokens per parameter as low as 0.25 \cite{slowrun_2026}. As such, memorization becomes a core concern, and regularization, correspondingly, emerges as a critical lever for data-constrained pretraining. Many classical deep-learning methods have therefore been revisited and applied to language models, such as weight decay, dropout, and weight tying \cite{merity2017regularizing, gal2016theoretically, zaremba2014recurrent}. More recently, techniques like data augmentations \cite{chen2026demystifying}, synthetic data \cite{maini2024rephrasing} and masked diffusion \cite{prabhudesai2026diffusion} have been proposed. It is therefore critical that a data-constrained model architecture have a regularizing effect. For example, \citet{chen2026model} finds that, when already overparameterized, further increasing parameters leads to overfitting, while adding depth at a fixed model size via looping does not.

\textbf{Looped and recurrent-depth Transformers.}
A looped Transformer ties the weights of a block and applies that block more than once, so the depth of a forward pass can exceed the number of stored parameters. Universal Transformers are the early instance, with one recurrent block and a halting rule that picks the depth at each position \cite{dehghani2018universal}. Geiping et al.\ scale the same idea to a latent recurrence deep enough to act as test-time compute, and train a 3.5B model of this form on 800B tokens \cite{geiping2025scaling}. The decoder is split into a prelude \(P\), a shared core \(R\), and a coda \(C\). On a token sequence \(x\), with \(r\) recurrences,
\begin{equation}
\begin{aligned}
e &= P(x), \\
s_0 &\sim \mathcal{N}(0, \sigma^2 I), \\
s_i &= R(e, s_{i-1}), \qquad i = 1, \ldots, r, \\
p &= C(s_r).
\end{aligned}
\label{eq:recurrent}
\end{equation}
The prelude maps tokens to a latent sequence \(e\). The core updates a latent state for \(r\) steps, and the coda reads the last state into next-token probabilities. The embedded input is part of every recurrence, since the update has to keep depending on the data. The core therefore opens with an adapter \(A: \mathbb{R}^{2d} \to \mathbb{R}^{d}\) that maps the concatenation of \(s_{i-1}\) and \(e\) back to width \(d\), and the transformer layers of the core run on that vector. A model is summarized by the triplet \((l_P, l_R, l_C)\), the layer counts of the three groups. Their large model uses \((2, 4, 2)\): eight stored layers unroll, at a mean recurrence of 32, to an effective depth of \(2 + 4 \times 32 + 2 = 132\). During training, \(r\) is sampled from a heavy-tailed distribution and gradients pass through only the last few iterations, which is what allows the same core to be run longer at test time.

The usual comparison fixes the FLOPs. Extra recurrences are compensated with fewer parameters, and under that constraint a looped model at best ties a depth-matched Transformer \cite{saunshi2025reasoning, schwethelm2026much}. However, in a data-optimal setting, extra compute can go entirely into recurrences without penalizing model size; an extra recurrence can now be used to improve validation loss (without test-time scaling). The recurrent-depth baseline in Section~\ref{sec:setup} is Equation~\eqref{eq:recurrent} with \(r\) fixed and the unique parameter count kept the same as the sequential baseline. Closely aligning with recurrent-depth Transformers, GLT applies the idea of reusing weights it to a graph of distinct blocks.

\textbf{Residual connections.}
A pre-norm residual adds each block's output onto one running stream with coefficient one \cite{he2016deep}. Unrolling that recurrence, the input to layer \(\ell\) is the token embedding plus every preceding block output,
\begin{equation}
h_{\ell}
= v_0 + \sum_{i=1}^{\ell-1} v_i ,
\label{eq:unroll}
\end{equation}
where \(v_0\) is the token embedding and \(v_i\) is the output of block \(i\). Every earlier output enters with the same fixed weight. The stream therefore grows with depth, and each new block is a smaller fraction of what the next block reads \cite{team2026attention}.

Attention residuals replace those fixed weights with a softmax over depth. Layer \(\ell\) has one learned query \(q_{\ell} \in \mathbb{R}^{d}\), shared across positions. The values are \(v_0, \ldots, v_{\ell-1}\), and the key for each value is its RMSNorm. The score is the unscaled dot product of the query with that key,
\begin{equation}
\begin{aligned}
\alpha_{i \to \ell}
&= \operatorname{softmax}_{i \in \{0,\ldots,\ell-1\}}
\!\left(
q_{\ell}^{\top} \operatorname{RMSNorm}(v_i)
\right), \\
h_{\ell}
&= \sum_{i=0}^{\ell-1} \alpha_{i \to \ell}\, v_i .
\end{aligned}
\label{eq:depthattn}
\end{equation}
The weights depend on the token through the key. They sum to one, so \(h_{\ell}\) is a convex combination of the embedding and the earlier block outputs, and its scale stays put as layers are added. Besides inspiring the residual connection-maxxing approach in this work, GLT's mixer, which computes the input to a given node by amalgamating the activations from every other block, is an adaptation of Equation~\eqref{eq:depthattn}. 

\section{Method}
\label{sec:method}

A Graph-Looped Transformer is a causal language model whose depth is a small complete graph, unrolled for several cycles (\cref{fig:glt}). It uses fewer unique blocks than a sequential decoder of the same width and reuses each block on every cycle, so additional cycles add compute while the parameter count stays fixed. This section specifies the block, the recurrence, the message mixer, and the initialization. Widths, depth, and the optimizer used in our runs are given in Sections~\ref{app:setup} and~\ref{sec:setup}.

\subsection{Decoder block}
\label{sec:block}

Each node is a pre-norm Llama decoder block \cite{grattafiori2024llama}. Attention is causal. A residual wraps the attention, and a second residual wraps the feed-forward. The block is specified in Section~\ref{app:block}.

An edge keeps only the feed-forward branch. For a stream \(x\),
\begin{equation}
f(x) = x + \mathrm{FFN}(\mathrm{RMSNorm}(x)).
\label{eq:edge}
\end{equation}
The edge is applied independently at each position. Tokens mix only inside node attention.

\subsection{Graph recurrence}
\label{sec:graph}

Let \(N\) be the number of nodes and \(C\) the number of cycles. Node \(i \in \{1,\ldots,N\}\) has its own block \(g_i\). Every ordered pair \((j, i)\), including the self-loop \(j = i\), has its own edge \(f_{j \to i}\). Those weights are reused on every cycle.

Write \(E \in \mathbb{R}^{T \times d}\) for the token embeddings and \(h_i^{(c)} \in \mathbb{R}^{T \times d}\) for the state of node \(i\) after its visit on cycle \(c\). A cycle visits the nodes in order \(1,\ldots,N\), and a message is visible to later nodes in the same cycle as soon as it is written. At the visit of node \(i\) on cycle \(c\), messages from sources \(j < i\) are the ones just written on this cycle, and messages from sources \(j \ge i\), including the self-loop, are the ones left by cycle \(c-1\). On the first cycle that second set is empty. Let \(\mathcal{S}_i^{(c)}\) be the set of sources with a stored message, and write \(m_{j \to i}\) for the message stored on pair \((j, i)\) at this visit. The node reads a mixed message \(\tilde{m}_i^{(c)}\), defined in Section~\ref{sec:mix}, and forms its input as
\begin{equation}
u_i^{(1)} = E + \tilde{m}_i^{(1)},
\label{eq:input-first}
\end{equation}
\begin{equation}
u_i^{(c)}
= \lambda_i^{\mathrm{skip}} \, h_i^{(c-1)}
+ \lambda_i^{\mathrm{emb}} \, E
+ \tilde{m}_i^{(c)},
\quad c > 1.
\label{eq:input}
\end{equation}
The empty mix is defined to be zero, so the first node on the first cycle receives \(E\) alone. The skip uses the state from the previous visit of the same node. The gates \(\lambda_i^{\mathrm{skip}}\) and \(\lambda_i^{\mathrm{emb}}\) are learned scalars, one pair per node. The state update and the write that follows it are
\begin{equation}
h_i^{(c)} = g_i\!\left(u_i^{(c)}\right),
\qquad
m_{i \to k}
= f_{i \to k}\!\left(h_i^{(c)}\right)
\label{eq:update}
\end{equation}
for every destination \(k\), except that the last node of the last cycle does not write. The self-loop \(f_{i \to i}\) is a learned map of the node's previous output. It sits beside the identity skip \(\lambda_i^{\mathrm{skip}} h_i^{(c-1)}\), which carries that same state forward with a learned scale.

\subsection{Attention-residual mixing}
\label{sec:mix}

Attention residuals \cite{team2026attention} replace each layer's input with a softmax over earlier layer outputs and the token embedding. The score is an unscaled dot product of a learned query with an RMSNorm key, and the embedding is one of the attended values.

GLT keeps that query, that key norm, and that softmax, and applies them to the messages on the graph. Three parts of the rule change. The softmax runs over stored edge messages, independently at each token. The score is divided by \(\sqrt{d}\). The identity skip and the token embedding are added after the mix, in Equations~\eqref{eq:input-first} and~\eqref{eq:input}, each with its own learned scale.

Node \(i\) has a query \(q_i \in \mathbb{R}^{d}\), shared across positions and across cycles. Keys are normalized messages. Values are the raw messages. With \(\mathcal{S} = \mathcal{S}_i^{(c)}\),
\begin{equation}
\alpha_{j \to i, t}
= \operatorname{softmax}_{j \in \mathcal{S}}
\!\left(
\frac{q_i^{\top} \operatorname{RMSNorm}(m_{j \to i, t})}{\sqrt{d}}
\right),
\label{eq:attnres}
\end{equation}
\begin{equation}
\tilde{m}_{i, t}^{(c)}
= \sum_{j \in \mathcal{S}} \alpha_{j \to i, t} \, m_{j \to i, t}.
\label{eq:mix}
\end{equation}
The coefficients in Equation~\eqref{eq:attnres} sum to one, so \(\tilde{m}_i^{(c)}\) is a convex combination of the messages on hand, added at coefficient one.

\subsection{Readout}
\label{sec:readout}

After the last cycle the model averages the \(N\) node states and applies a final RMSNorm and the untied output matrix,
\begin{equation}
z
= W_{U} \,
\operatorname{RMSNorm}\!\left(
\frac{1}{N} \sum_{i=1}^{N} h_i^{(C)}
\right).
\label{eq:readout}
\end{equation}
Training minimizes the mean next-token cross-entropy of \(z\).

\subsection{Initialization and scale}
\label{sec:init}

Linear weights and the token embedding are drawn from \(\mathcal{N}(0, d^{-1/2})\). RMSNorm scales start at one. The down-projection of every edge is set to zero, so each \(f_{j \to i}\) is the identity at initialization and every message begins as a copy of its source state. Node blocks keep the random initialization, so each node is a random residual map from the first step. The gates start at \(\lambda_i^{\mathrm{skip}} = 1\) and \(\lambda_i^{\mathrm{emb}} = 0.1\), and every query starts at zero. A zero query makes Equation~\eqref{eq:attnres} uniform, and the identity edges make each message a copy of its source, so the first cycle adds to each node the mean of the node states already computed earlier in that cycle.

\section{Experiments}
\label{sec:experiments}

\subsection{Experimental setup}
\label{sec:setup}

We train in a data-constrained regime with compute left free. The training set is 30M unique FineWeb tokens and the validation set is the preceding 5M, both packed to length \(T = 2048\) with the GPT-2 tokenizer. The reported number is validation cross-entropy at the end of the cosine, after the learning rate has reached zero. Unique parameters may not exceed the sequential baseline at the same size. Extra depth, extra cycles, extra recurrences, and extra epochs are allowed, so the comparison is at a fixed token budget and a fixed parameter cap.

The sequential baseline is a pre-norm Llama, already tuned for this data-constrained, infinite-compute setting \cite{kim2026pre}. Each block runs once, in order. Depth, hidden width, and head count follow that work. Weight decay and training for several epochs are the known levers in this setting. At each size an independent coordinate descent sweeps the learning-rate multiplier, the epoch count, the weight decay, and the batch size (\cref{tab:grid} and Section~\ref{app:cd}), on a ladder of 74M, 180M, 443M, and 1.11B parameters. Widths and the optimizer are in Section~\ref{app:setup}. The largest of these is the run used below: 16 layers at width \(d = 2048\), trained for 4 epochs at multiplier \(0.15\) and weight decay \(1.0\). Five seeds of that run have mean validation loss \(3.9342\) and sample standard deviation \(0.0010\) (\cref{tab:seeds}). A gap of at most \(0.002\), about two standard deviations, is treated as a tie. Comparisons below use seed 0, which scores \(3.9338\), with training cross-entropy \(2.928\). The same recipe for 8 epochs finishes at \(4.120\): the extra pass over the 30M tokens overfits.

The recurrent-depth baseline is trained at each cap on the ladder \cite{geiping2025scaling}. A prelude embeds the tokens, a shared core is repeated, and a coda reads the last state. Every size uses twelve recurrences, one above the forward that matches the linear FLOPs of the size-L GLT at eight cycles, and the same coordinate descent selects the learning-rate multiplier, the epoch count, and the weight decay, with the batch held at \(65{,}536\). The blocks, the adapter, and the kept runs are in Section~\ref{app:huginn}. An illustration of both baselines can be found in Figure \ref{fig:glt}.

GLT in the main comparison uses \(N = 7\) and \(C = 8\), for 1.05B unique parameters (\cref{tab:arch}). One forward applies each node once per cycle, 56 node calls, and 385 edge blocks. Component ablations below are one change on a named parent, usually at 4 epochs, multiplier \(0.15\), and weight decay \(1.0\), unless the row says otherwise.

\subsection{Lower loss at every size}
\label{sec:scaling}

GLT lowers validation loss at every size on the ladder, on the same 30M tokens and under the same parameter cap (\cref{fig:scaling}, \cref{tab:fig2}). Each point retunes the learning-rate multiplier, the epoch count, and the weight decay by the same coordinate descent \cite{kim2026pre}. The procedure and the kept hyperparameters are in Section~\ref{app:cd}. The 1.05B GLT is \(0.156\) below the 1.11B sequential baseline.

The loss keeps falling at the largest size, so the best loss of a ladder is the value it would reach at infinite parameter count. We estimate that value by the asymptote of a power law in the parameter count, following \citet{kim2026pre}. With \(N\) the number of parameters in billions, nonlinear least squares fits
\begin{equation}
\hat{\mathcal{L}}(N) = \frac{A}{N^{\alpha}} + E
\label{eq:asymptote}
\end{equation}
to the four sizes of each ladder. The sequential baseline, the recurrent-depth baseline, and GLT fit
\begin{equation}
\begin{aligned}
\hat{\mathcal{L}}_{\mathrm{seq}}(N) &= \frac{0.0138}{N^{0.95}} + 3.920, \\
\hat{\mathcal{L}}_{\mathrm{rd}}(N) &= \frac{0.0084}{N^{1.14}} + 3.852, \\
\hat{\mathcal{L}}_{\mathrm{GLT}}(N) &= \frac{0.0364}{N^{0.64}} + 3.742.
\end{aligned}
\label{eq:asymptote-fit}
\end{equation}
The dotted lines in \cref{fig:scaling} are the three asymptotes \(E\). The sequential baseline approaches \(3.920\), recurrent depth approaches \(3.852\), and GLT approaches \(3.742\).

The triangles in \cref{fig:scaling} are the recurrent-depth baseline. Every size uses twelve recurrences, one above the forward that matches the linear FLOPs of the size-L GLT at eight cycles. The ladder lies between the other two at every cap. Its floor is \(0.068\) below the sequential baseline, and GLT's floor is \(0.110\) lower still. A shared core lowers the floor, and the graph lowers it further. The ordering is the same at every size, and the 180M GLT is already below the 1.11B recurrent-depth model.

\finding{Under a fixed token budget and a fixed parameter cap, GLT lowers validation loss at every size on the ladder, by about \(0.14\) to \(0.16\) nats. A 180M GLT scores better than the recurrent-depth baseline at every size and better than the 1.11B sequential baseline.}

\subsection{Ablations}
\label{sec:ablations}

GLT is quite different from the canonical Transformers architecture. Many architectural decisions thus cannot be copied from or inspired by existing frontier models, while many others are GLT-specific. As a result, we conducted extensive ablation studies over every aspect of our proposed method.

Each subsection changes one component while keeping the rest at the parent named in the caption. The parent is typically an earlier and smaller GLT than the one in \cref{tab:arch} due to practical reasons: Running C=8 and N=7 for every ablation is prohibitively expensive, and most ablations were conducted while GLT is being developed as a method. Ablations that were not adopted, including per-cycle weights, are in Section~\ref{app:additional}.

\subsubsection{Cycles}
\label{sec:ablate-cycles}

\begin{figure}[t]
  \centering
  \includegraphics[width=\columnwidth]{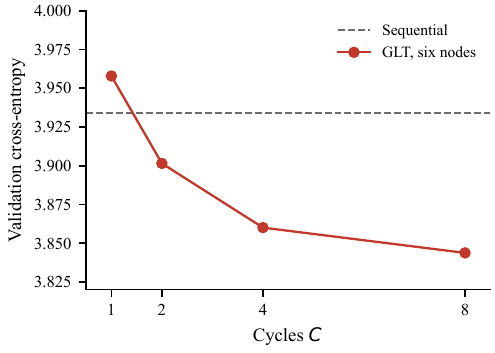}
  \caption{Validation cross-entropy against cycle count on the six-node parent (attention-plus-MLP edges, scalar mix, last-node readout, 4 epochs). The dashed line is the sequential baseline.}
  \label{fig:cycles}
\end{figure}

Cycles reuse the same weights, so \(C\) changes compute and leaves the parameter count fixed (\cref{fig:cycles}). The parent is a six-node graph with attention-plus-MLP edges, a scalar mix, and the last node as the readout, trained for 4 epochs. One cycle is a single sweep. Each doubling runs the same nodes again on the messages the previous cycle wrote. The drops shrink, from \(0.056\) to \(0.041\) to \(0.016\). The same power law as Equation~\eqref{eq:asymptote}, with the cycle count in place of the parameter count, fits these four runs:
\begin{equation}
\hat{\mathcal{L}}(C) = \frac{0.148}{C^{0.74}} + 3.810.
\label{eq:cycles-fit}
\end{equation}
The fitted asymptote is \(3.810\). Eight cycles sit \(0.034\) above it, so further cycles buy little of the remaining loss. On the later seven-node model with a softmax mix, ten cycles tie eight.

\finding{More cycles lower validation loss, with diminishing returns. The drop shrinks from \(0.056\) to \(0.041\) to \(0.016\), eight cycles sit \(0.034\) above the asymptote, and ten cycles tie eight.}
  {Eight cycles.}

\subsubsection{Edges}
\label{sec:ablate-edges}

\cref{tab:edges} changes the function on each directed pair and keeps six XL nodes with a skinny edge. The stream width is \(d = 2048\). On a source state \(x \in \mathbb{R}^{T \times d}\), a linear edge applies a bias-free matrix independently at each position,
\begin{equation*}
m_{\mathrm{lin}} = x W, \quad W \in \mathbb{R}^{d \times d}.
\end{equation*}
\(W\) is initialized at zero, so \(m_{\mathrm{lin}}\) starts as the zero vector. An attention-only edge is the residual
\begin{equation*}
m_{\mathrm{attn}} = x + \mathrm{Attn}(\mathrm{RMSNorm}(x)).
\end{equation*}
Attention uses 8 query heads and 4 key-value heads of dimension 128, and the same rotary embeddings as the node. The query projection is a bias-free map into \(\mathbb{R}^{1024}\), the key and value projections are bias-free maps into \(\mathbb{R}^{512}\), and the output projection maps \(\mathbb{R}^{1024}\) back to \(\mathbb{R}^{d}\). That output projection is initialized at zero, so \(m_{\mathrm{attn}}\) starts as a copy of \(x\). Mix only stores the source state, and the scalar mixer combines those copies. Attention plus MLP places a skinny decoder block on every ordered pair,
\begin{equation*}
\begin{aligned}
y &= x + \mathrm{Attn}(\mathrm{RMSNorm}(x)), \\
m_{\mathrm{block}} &= y + \mathrm{FFN}(\mathrm{RMSNorm}(y)).
\end{aligned}
\end{equation*}
The feed-forward is the bias-free SwiGLU of Section~\ref{app:block}, with hidden width 1472. Its gate and up matrices lie in \(\mathbb{R}^{d \times 1472}\), and its down matrix lies in \(\mathbb{R}^{1472 \times d}\). A feed-forward edge keeps that SwiGLU, which is Equation~\eqref{eq:edge} at this width. The down matrix is initialized at zero, and so is the attention output projection inside \(m_{\mathrm{block}}\), so both messages start as copies of \(x\). The feed-forward edge ties attention plus MLP at two cycles and uses fewer parameters. The tie holds after that: at four cycles the feed-forward edge is \(0.004\) below attention plus MLP, and at eight cycles the two tie. We keep the feed-forward edge.

\begin{table}[t]
  \caption{Edge function on the six-node, \(C = 2\) parent. XL nodes and skinny edges are held fixed.}
  \label{tab:edges}
  \begin{center}
    \begin{small}
      \begin{tabular}{lrr}
        \toprule
        Edge & Params & Val \\
        \midrule
        Linear \(d \to d\) & 0.70B & 4.4015 \\
        Attention only & 0.77B & 4.0837 \\
        Mix only, no edge block & 0.55B & 3.9207 \\
        Attention + MLP & 1.10B & 3.9015 \\
        Feed-forward & 0.87B & 3.8995 \\
        \bottomrule
      \end{tabular}
    \end{small}
  \end{center}
  \vskip -0.1in
\end{table}

\finding{A feed-forward edge ties attention plus MLP at two and eight cycles, and is \(0.004\) below it at four, at a lower parameter count.}
  {A feed-forward edge.}

\subsubsection{Model shape}
\label{sec:ablate-width}

Heuristics about layer dimensions for the sequential baseline are not applicable to GLT's unique architecture. We therefore ablate the model shape by investigating how parameters should be allocated between the nodes and edges (\cref{tab:width}). The stream width stays \(d = 2048\). An XL node has 16 query heads and 8 key-value heads of dimension 128, so the query projection is a bias-free map into \(\mathbb{R}^{d}\) and the key and value projections are bias-free maps into \(\mathbb{R}^{1024}\). Its SwiGLU has hidden width 7168: the gate and up matrices lie in \(\mathbb{R}^{d \times 7168}\) and the down matrix lies in \(\mathbb{R}^{7168 \times d}\). A skinny block is the attention of Section~\ref{sec:ablate-edges}, with 8 query heads and 4 key-value heads of dimension 128 and SwiGLU hidden width 1472. The baseline split is six XL nodes and a unique skinny attention-plus-MLP edge on every ordered pair, the Attention + MLP row of \cref{tab:edges}: \(1.10\)B parameters and validation loss \(3.9015\). Several model shape ideas are explored here.

\textit{Alternative dimension ratios.} \textbf{Skinny nodes, fat edges} makes each node the skinny block and gives every ordered pair its own attention-plus-MLP edge at hidden width \(2592\), so the edge gate and up matrices lie in \(\mathbb{R}^{d \times 2592}\) and the down matrix lies in \(\mathbb{R}^{2592 \times d}\). \textbf{Wider attention inside the node} keeps the six-node feed-forward edge at two cycles and moves the parameters inside each node: \(32\) query heads and \(16\) key-value heads of dimension \(128\), with the query projection a bias-free map into \(\mathbb{R}^{4096}\) and the key and value projections bias-free maps into \(\mathbb{R}^{d}\), and the node SwiGLU at hidden width \(5120\). Neither ablation performs better than the baseline \(3.9015\).

\textit{Shared edge.} Tying one block across every ordered pair replaces 36 edge blocks with one, and the freed parameters can be spent on the nodes, potentially leading to performance gains. \textbf{One shared XL edge} ties one XL decoder block across every ordered pair and leaves the nodes at XL width. Thus, the model is much smaller at \(0.60\)B. \textbf{One shared edge, fat node FFN} uses the skinny attention-plus-MLP block once. The saved parameters sit in the node SwiGLU, at hidden width \(22016\), so the gate and up matrices lie in \(\mathbb{R}^{d \times 22016}\) and the down matrix lies in \(\mathbb{R}^{22016 \times d}\). \textbf{\(N{=}14\), one shared XL edge} ties that same XL block for all edges, then increases the number of nodes to $N=14$. At \(1.06\)B it scores \(3.8782\), \(0.023\) better than the baseline; the first two underperform.

\textit{Attention-only edges.} The SwiGLU is removed from each edge, and the spared parameters are spent on two more XL nodes. \textbf{\(N{=}8\), unique attention, \(C{=}2\)} places a unique attention-only edge on every ordered pair of eight XL nodes. At \(1.06\)B it scores \(3.9010\), which ties the baseline. \textbf{\(N{=}8\), unique attention, \(C{=}4\)} runs that graph for four cycles and scores \(3.8906\), underperforming against \(3.8601\) for the six-node attention-plus-MLP model at four cycles.

On the eight-cycle feed-forward graph, with mean readout and multiplier \(0.18\), three ways of spending the edge-attention parameters are compared. \textbf{Wider edges} raise each feed-forward edge to hidden width \(2559\), so the gate and up matrices lie in \(\mathbb{R}^{d \times 2559}\) and the down matrix lies in \(\mathbb{R}^{2559 \times d}\). \textbf{Wider node FFN} raises the node SwiGLU to hidden width \(13695\), with gate and up matrices in \(\mathbb{R}^{d \times 13695}\) and the down matrix in \(\mathbb{R}^{13695 \times d}\). \textbf{\(N{=}7\), skinny edges} keeps the skinny feed-forward edge, \(49\) edges in all. The seventh node scores \(3.8169\), below the wider edge at \(3.8286\) and the wider node feed-forward at \(3.8318\). We keep seven XL nodes and a skinny feed-forward edge.

\begin{table}[t]
  \caption{Where the parameters sit. The baseline is the Attention + MLP row of \cref{tab:edges}. Rows above the line use \(C = 2\), except the four-cycle row. Wider attention inside the node uses feed-forward edges. The last three rows use eight cycles, feed-forward edges, mean readout, and multiplier \(0.18\).}
  \label{tab:width}
  \begin{center}
    \begin{small}
      \begin{tabular}{lrr}
        \toprule
        Split & Params & Val \\
        \midrule
        Skinny nodes, fat edges & 1.10B & 3.9205 \\
        Wider attention inside the node & 0.87B & 3.9265 \\
        One shared XL edge & 0.60B & 3.9097 \\
        One shared edge, fat node FFN & 1.11B & 3.9781 \\
        \(N{=}14\), one shared XL edge & 1.06B & 3.8782 \\
        \(N{=}8\), unique attention, \(C{=}2\) & 1.06B & 3.9010 \\
        \(N{=}8\), unique attention, \(C{=}4\) & 1.06B & 3.8906 \\
        \midrule
        Wider edges & 1.11B & 3.8286 \\
        Wider node FFN & 1.11B & 3.8318 \\
        \(N{=}7\), skinny edges & 1.05B & 3.8169 \\
        \bottomrule
      \end{tabular}
    \end{small}
  \end{center}
  \vskip -0.1in
\end{table}

\finding{A seventh node with skinny edges beats a wider edge and a wider node feed-forward.}
  {Seven XL nodes.}

\subsubsection{Topology and visit order}
\label{sec:ablate-topo}

We initially formulate GLT as a complete graph that has an edge for every ordered pair \((j, i)\), including the self-loop \(j = i\), and a cycle visits the nodes in order \(1,\ldots,N\). Here, we ablate which edges exist and the order in which the six nodes are visited. Note that at the visit of node \(i\), a source \(j < i\) contributes the message it wrote earlier in this cycle, and a source \(j \ge i\) contributes the message it left on the previous cycle. The parent is two cycles, with a unique skinny attention-plus-MLP edge. The results are in \cref{tab:topo}.

No embedding gate initializes \(\lambda_i^{\mathrm{emb}}\) at zero. The parent initializes it at \(0.1\). After a node's first visit, the input then starts as the identity skip plus the mixed messages. No self-loops removes the learned map \(f_{i \to i}\). The identity skip \(\lambda_i^{\mathrm{skip}} h_i^{(c-1)}\) remains. Spending those six edge blocks on the other thirty, at SwiGLU hidden width \(1984\), keeps the skinny attention of 8 query heads and 4 key-value heads of dimension 128. The gate and up matrices then lie in \(\mathbb{R}^{d \times 1984}\) and the down matrix lies in \(\mathbb{R}^{1984 \times d}\). That row is \(0.010\) below the complete graph. While removing self-loops appears promising, we find that, in a setting that aligns closer with the final architecture, this setting does marginally worse. Specifically, in a setting with seven XL nodes, feed-forward edges, eight cycles, mean readout, multiplier 0.18, and a softmax mixer, no self-loop scores 0.007 worse in val loss.

Forward only keeps an edge \(j \to i\) when \(j < i\), and keeps the self-loops, so within a cycle a node reads only nodes visited earlier. Jacobi lets every node read the messages of the previous cycle, and writes the new messages only after every node has been computed. Reverse order visits \(N,\ldots,1\), so the fresh messages are the ones from higher-numbered nodes. A learned permutation replaces that order with one order for every cycle and every sequence. Its logits are a matrix \(L \in \mathbb{R}^{N \times N}\), with \(4\) on the diagonal and \(0\) elsewhere, so the order starts as \(1,\ldots,N\). Each visit takes the unused node with the largest logit.

\begin{table}[t]
  \caption{Topology and visit order on the six-node, \(C = 2\) parent.}
  \label{tab:topo}
  \begin{center}
    \begin{small}
      \begin{tabular}{lrr}
        \toprule
        Variant & Params & Val \\
        \midrule
        Complete, order \(1,\ldots,N\) & 1.10B & 3.9015 \\
        No embedding gate & 1.10B & 3.9058 \\
        No self-loops & 1.01B & 3.9061 \\
        No self-loops, edges at width 1984 & 1.10B & 3.8914 \\
        Forward only & 0.87B & 3.9361 \\
        Learned permutation & 1.10B & 4.0432 \\
        Jacobi & 1.10B & 4.1032 \\
        Reverse order & 1.10B & 4.1422 \\
        \bottomrule
      \end{tabular}
    \end{small}
  \end{center}
  \vskip -0.1in
\end{table}

\finding{Across the board, the ablations do not outperform a complete graph with a fixed order \(1,\ldots,N\).}
  {The complete graph in order \(1,\ldots,N\).}

\subsubsection{Mixer}
\label{sec:ablate-mix}

Each node receives messages from every other node. In this section, we ablate various methods for mixing messages (\cref{tab:mix}). The parent is the seven-node feed-forward graph at eight cycles, with mean readout, multiplier \(0.18\), and 4 epochs. The stream width is \(d = 2048\). Rows below the line are the six-node graph at multiplier \(0.15\).

A scalar gate is one learned coefficient \(\lambda_{j \to i}\) per edge, and the mix is their weighted sum,
\begin{equation*}
\tilde{m}_i = \sum_{j} \lambda_{j \to i}\, m_{j \to i}.
\end{equation*}
A softmax uses those coefficients as scores and has no query,
\begin{equation*}
\tilde{m}_i = \sum_{j} \operatorname{softmax}_{j}(\lambda_{j \to i})\, m_{j \to i}.
\end{equation*}
RMSNorm on the messages applies the same scores to \(\operatorname{RMSNorm}(m_{j \to i})\) in place of \(m_{j \to i}\), and ties the unnormalized softmax. Putting the identity skip and the token embedding inside that softmax, as further values, raises the loss by \(0.022\).

GAT, rank 32, builds the score from the destination state. A bias-free map \(W_q \in \mathbb{R}^{d \times 32}\) reads that state, and a bias-free map \(W_k \in \mathbb{R}^{d \times 32}\) reads each message. The score is their dot product divided by \(\sqrt{32}\), and both maps start at zero, so the mix starts as a uniform average. On this graph it is \(0.016\) above the softmax. 

A mean of the written messages replaces the learned weights with
\begin{equation*}
\tilde{m}_i = \frac{1}{|\mathcal{S}_i|} \sum_{j \in \mathcal{S}_i} m_{j \to i}.
\end{equation*}
With the mean of nodes as the readout it is \(0.018\) above that readout.

Finally, we investigate attention residuals, which make the mix depend on the token. A scalar gate uses the same coefficient at every position. Node \(i\) has one learned query \(q_i \in \mathbb{R}^{d}\), shared across positions, and the score at each position is that query dotted with the message. The published score is the unscaled product \(q_i^{\top} \operatorname{RMSNorm}(m_{j \to i})\). The query starts at zero, so the mix starts as a uniform average. At \(d = 2048\) an unscaled product grows like \(\sqrt{d}\). The unscaled row also dots \(q_i\) with the raw message, so the message norm enters the score. The softmax then locks onto one message and the gradient through it vanishes. When trained using attention residuals out-of-the-box, it diverges.

Equation~\eqref{eq:attnres} divides the score by \(\sqrt{d}\), so a query of ordinary size yields a score of ordinary size. The key remains an RMSNorm of the message, trained at the RMSNorm learning rate, \(0.01\) times the scalar rate of \(0.09\) used at multiplier \(0.18\). At the scalar rate the key gain inflates every key and the scores saturate again. The values stay the raw messages, so their magnitude still reaches the node. Weight decay \(1.0\) on the query pulls it toward its zero initialization, and several messages keep a share of the mix. The identity skip and the token embedding stay outside the softmax and are added as in Equation~\eqref{eq:input}. Putting them inside raises the loss by \(0.028\), from \(3.8005\) to \(3.8281\). We keep the scaled mixer, with the skip outside and with weight decay on the query.

\begin{table}[t]
  \caption{Message mixer. Rows above the line are the seven-node, \(C = 8\) graph with mean readout, multiplier \(0.18\), and 4 epochs. Rows below the line are the six-node graph at multiplier \(0.15\).}
  \label{tab:mix}
  \begin{center}
    \begin{small}
      \begin{tabular}{lr}
        \toprule
        Mixer & Val \\
        \midrule
        Scalar gates & 3.8169 \\
        Softmax over messages & 3.8139 \\
        \quad RMSNorm on the messages & 3.8141 \\
        \quad skip and embedding inside & 3.8357 \\
        GAT, rank 32 & 3.8295 \\
        Attention residual, unscaled & diverged \\
        Attention residual, scaled, query WD \(1.0\) & 3.8005 \\
        \quad skip and embedding inside & 3.8281 \\
        \midrule
        Mean of messages, \(C{=}8\), mean readout & 3.8442 \\
        \bottomrule
      \end{tabular}
    \end{small}
  \end{center}
  \vskip -0.1in
\end{table}

\finding{Attention residual as a mixer has the lowest loss, but only when scaled by a factor of \(1/\sqrt{d}\) and with weight decay on the query. The identity skip and token embeddings should stay outside the mixer.}
  {The scaled mixer, with the identity skip outside the softmax.}

\subsubsection{Readout}
\label{sec:ablate-readout}

The final RMSNorm and the unembedding layer canonically reads the output of the last decoder block. While reading from the last node/block aligns best with convention, there is no inductive bias for why this readout method should work best in the case of GLT. This ablation section explores various readout methods by changing the vector that the unembedding layer reads. The \(C = 2\) and \(C = 8\) columns are six nodes with attention-plus-MLP edges and multiplier \(0.15\). The lr\(\times 0.18\) column is that six-node graph at the later multiplier. The \(N = 7\) column uses feed-forward edges and the same multiplier. The ablation parent reads the last node. The main model reads the mean, Equation~\eqref{eq:readout}.

The last-node readout is \(h_N^{(C)}\). The mean of nodes pools the \(N\) states after the last cycle,
\begin{equation*}
\frac{1}{N}\sum_{i=1}^{N} h_i^{(C)}.
\end{equation*}
The mean of all visits pools every node after every cycle, \(CN\) states in all. A softmax over nodes learns one logit per node, \(r \in \mathbb{R}^{N}\), initialized at \(0\) except \(r_N = 4\), so the readout starts on the last node, and returns \(\sum_i \operatorname{softmax}(r)_i\, h_i^{(C)}\). The mean of logits applies the shared output head to each final state and averages those logit vectors. A block after the mean applies one skinny decoder block to the pooled state: 8 query heads and 4 key-value heads of dimension 128, and a SwiGLU of hidden width \(1261\), so the gate and up matrices lie in \(\mathbb{R}^{d \times 1261}\) and the down matrix lies in \(\mathbb{R}^{1261 \times d}\). The attention output projection and the down matrix start at zero, so the block starts as the identity. The mean of logits was not rerun on seven nodes.

At two cycles, the mean of logits and the extra block beat the mean of node states. After the later multiplier is stacked, the block is \(0.003\) above the mean on seven nodes, and the mean of logits is \(0.004\) above the mean on six nodes. We keep the mean of the final node states.

\begin{table}[t]
  \caption{Readout. The \(C = 2\) and \(C = 8\) columns use six nodes, attention-plus-MLP edges, and multiplier \(0.15\). The lr\(\times 0.18\) column is that six-node graph at the later multiplier. The \(N = 7\) column uses feed-forward edges and the same multiplier.}
  \label{tab:readout}
  \begin{center}
    \begin{small}
      \begin{tabular}{lrrrr}
        \toprule
        Readout & \(C{=}2\) & \(C{=}8\) & lr\(\times 0.18\) & \(N{=}7\) \\
        \midrule
        Last node & 3.9015 & 3.8438 & 3.8299 & --- \\
        Mean of nodes & 3.8805 & 3.8265 & 3.8242 & 3.8169 \\
        Mean of all visits & 3.8780 & --- & --- & --- \\
        Softmax over nodes & 3.8857 & 3.8382 & --- & --- \\
        Mean of logits & 3.8703 & --- & 3.8283 & --- \\
        Mean, then a block & 3.8621 & --- & 3.8208 & 3.8202 \\
        \bottomrule
      \end{tabular}
    \end{small}
  \end{center}
  \vskip -0.1in
\end{table}

\finding{Last-node readout performs the worst out of all the alternatives. The simple strategy of mean of all final nodes performs better or on par with more complex aggregation strategies.}
  {The mean of the final node states.}

\section{Discussion}
\label{sec:discussion}

The search space for data-optimal model architectures remains relatively unexplored, and this work represents an early probe of that space. When the goal shifts from data-abundant and compute-constrained to the opposite, we land on a markedly different model design: a small complete graph of decoder blocks, reused for several cycles. Several techniques are discovered that, to the best of our knowledge, have not been applied to language models:
\begin{list}{\textbullet}{%
  \setlength{\leftmargin}{1.15em}%
  \setlength{\labelwidth}{0.5em}%
  \setlength{\labelsep}{0.4em}%
  \setlength{\itemsep}{0pt}%
  \setlength{\parsep}{0pt}%
  \setlength{\topsep}{4pt}%
  \setlength{\partopsep}{0pt}%
  \setlength{\parskip}{0pt}}
\item A learned feed-forward on the residual from every block to every block, in both directions.
\item Each block receives the output of every other block. The outputs are mixed with an adapted attention residual.
\item Instead of feeding the output of the last block to the unembedding layer, we feed the average of all blocks in the last cycle.
\end{list}
{\parskip=0pt The results are promising: on a fixed token budget and a matched parameter cap, GLT lowers validation loss at every model size by about 0.14 to 0.16 nats compared to a sequential baseline. Compared to the recurrent-depth baseline at the same parameter caps, GLT is lower by 0.059 to 0.082 nats.\par}



\section*{Acknowledgements}

We thank Jayden Teoh, Alexi Gladstone, Bishwas Mandal, Serdar Gülbahar, Ethan Baron, and Hrithik Ravi for their support and input for this project.

\bibliography{paper}

@article{geiping2025scaling,
  title={Scaling up Test-Time Compute with Latent Reasoning: A Recurrent Depth Approach},
  author={Geiping, Jonas and McLeish, Sean and Jain, Neel and Kirchenbauer, John and Singh, Siddharth and Bartoldson, Brian R. and Kailkhura, Bhavya and Bhatele, Abhinav and Goldstein, Tom},
  journal={arXiv preprint arXiv:2502.05171},
  year={2025}
}

@article{team2026attention,
  title={Attention residuals},
  author={{Kimi Team} and others},
  journal={arXiv preprint arXiv:2603.15031},
  year={2026}
}

@misc{epoch2026aichipproduction,
title={Global AI computing capacity is doubling every 7 months},
author={Josh You and Venkat Somala and Yafah Edelman and Luke Emberson},
year={2026},
url={https://epoch.ai/data-insights/ai-chip-production},
note={Accessed: 2026-10-01}}

@misc{villalobos2024run,
      title={Will we run out of data? Limits of LLM scaling based on human-generated data}, 
      author={Pablo Villalobos and Anson Ho and Jaime Sevilla and Tamay Besiroglu and Lennart Heim and Marius Hobbhahn},
      year={2024},
      eprint={2211.04325},
      archivePrefix={arXiv},
      primaryClass={cs.LG}
}

@article{grattafiori2024llama,
  title={The llama 3 herd of models},
  author={Grattafiori, Aaron and Dubey, Abhimanyu and Jauhri, Abhinav and Pandey, Abhinav and Kadian, Abhishek and Al-Dahle, Ahmad and Letman, Aiesha and Mathur, Akhil and Schelten, Alan and Vaughan, Alex and others},
  journal={arXiv preprint arXiv:2407.21783},
  year={2024}
}

@article{shazeer2020glu,
  title={Glu variants improve transformer},
  author={Shazeer, Noam},
  journal={arXiv preprint arXiv:2002.05202},
  year={2020}
}

@article{su2024roformer,
  title={Roformer: Enhanced transformer with rotary position embedding},
  author={Su, Jianlin and Ahmed, Murtadha and Lu, Yu and Pan, Shengfeng and Bo, Wen and Liu, Yunfeng},
  journal={Neurocomputing},
  volume={568},
  pages={127063},
  year={2024},
  publisher={Elsevier}
}

@inproceedings{ainslie2023gqa,
  title={Gqa: Training generalized multi-query transformer models from multi-head checkpoints},
  author={Ainslie, Joshua and Lee-Thorp, James and De Jong, Michiel and Zemlyanskiy, Yury and Lebr{\'o}n, Federico and Sanghai, Sumit},
  booktitle={Proceedings of the 2023 conference on empirical methods in natural language processing},
  pages={4895--4901},
  year={2023}
}

@article{zhang2019rmsnorm,
  title={Root mean square layer normalization},
  author={Zhang, Biao and Sennrich, Rico},
  journal={Advances in neural information processing systems},
  volume={32},
  year={2019}
}

@article{liu2025muon,
  title={Muon is scalable for llm training},
  author={Liu, Jingyuan and Su, Jianlin and Yao, Xingcheng and Jiang, Zhejun and Lai, Guokun and Du, Yulun and Qin, Yidao and Xu, Weixin and Lu, Enzhe and Yan, Junjie and others},
  journal={arXiv preprint arXiv:2502.16982},
  year={2025}
}

@article{jha2026data,
  title={Data Scarcity and Model Sparsity: Mixtures-of-Experts Overfit More to Repeated Data},
  author={Jha, Atindra and Li, Margaret and Leskovec, Jure and Liang, Percy and Zettlemoyer, Luke},
  journal={arXiv preprint arXiv:2609.11917},
  year={2026}
}

@inproceedings{kim2026pre,
  title={Pre-training under infinite compute},
  author={Kim, Konwoo and Kotha, Suhas and Liang, Percy and Hashimoto, Tatsunori},
  booktitle={International Conference on Learning Representations},
  volume={2026},
  pages={74596--74636},
  year={2026}
}

@misc{slowrun_2026,
  author       = {Akshay Vegesna and Samip Dahal and Chinmay Karkar and
                  Bishwas Mandal and Shmuel Berman and Zhiwei Xu},
  title        = {Slowrun: Language modeling with infinite compute, fixed data},
  year         = {2026},
  url          = {https://github.com/qlabs-eng/slowrun}
}

@misc{modded_nanogpt_2024,
  author       = {Keller Jordan and Jeremy Bernstein and Brendan Rappazzo and
                  @fernbear.bsky.social and Boza Vlado and You Jiacheng and
                  Franz Cesista and Braden Koszarsky and @Grad62304977},
  title        = {modded-nanogpt: Speedrunning the NanoGPT baseline},
  year         = {2024},
  url          = {https://github.com/KellerJordan/modded-nanogpt}
}

@article{xiao2025muddformer,
  title={Muddformer: Breaking residual bottlenecks in transformers via multiway dynamic dense connections},
  author={Xiao, Da and Meng, Qingye and Li, Shengping and Yuan, Xingyuan},
  journal={arXiv preprint arXiv:2502.12170},
  year={2025}
}

@inproceedings{zhou2025value,
  title={Value residual learning},
  author={Zhou, Zhanchao and Wu, Tianyi and Jiang, Zhiyun and Obeid, Fares and Lan, Zhenzhong},
  booktitle={Proceedings of the 63rd Annual Meeting of the Association for Computational Linguistics (Volume 1: Long Papers)},
  pages={28341--28356},
  year={2025}
}

@article{dehghani2018universal,
  title={Universal transformers},
  author={Dehghani, Mostafa and Gouws, Stephan and Vinyals, Oriol and Uszkoreit, Jakob and Kaiser, {\L}ukasz},
  journal={arXiv preprint arXiv:1807.03819},
  year={2018}
}

@article{chen2026model,
  title={How model growth, recursion, and boundary operators influence scaling exponents},
  author={Chen, Zixi and Vegesna, Akshay and Dahal, Samip and Wilson, Andrew Gordon},
  journal={arXiv preprint arXiv:2609.19107},
  year={2026}
}

@article{baron2026improving,
  title={Improving Data-Constrained Scaling with Hyperparameter Transfer and Ensembling},
  author={Baron, Ethan and Berman, Shmuel and Satheesh, Anirudh and Vegesna, Akshay and Dahal, Samip and Wilson, Andrew Gordon},
  journal={arXiv preprint arXiv:2610.37842},
  year={2026}
}

@article{muennighoff2023scaling,
  title={Scaling data-constrained language models},
  author={Muennighoff, Niklas and Rush, Alexander and Barak, Boaz and Le Scao, Teven and Tazi, Nouamane and Piktus, Aleksandra and Pyysalo, Sampo and Wolf, Thomas and Raffel, Colin},
  journal={Advances in Neural Information Processing Systems},
  volume={36},
  pages={50358--50376},
  year={2023}
}

@article{lovelace2026prescriptive,
  title={Prescriptive scaling laws for data constrained training},
  author={Lovelace, Justin and Belardi, Christian and Kundurthy, Srivatsa and Sudhakar, Shriya and Weinberger, Kilian Q},
  journal={arXiv preprint arXiv:2605.01640},
  year={2026}
}

@article{qin2026bridging,
  title={Bridging Compute-and Data-Optimal Pretraining},
  author={Qin, Tian and Hamidieh, Kimia and Alvarez-Melis, David},
  journal={arXiv preprint arXiv:2607.25271},
  year={2026}
}

@article{chen2026demystifying,
  title={Demystifying Training-Time Augmentation for Data-Constrained Language Model Pretraining},
  author={Michael Chen and Xi-Kun Zhang and Fan Bai and Zheng-Ding Hu and Zhen D. Wang},
  journal={ArXiv},
  year={2026},
  volume={abs/2606.16246},
}

@article{prabhudesai2026diffusion,
  title={Diffusion beats autoregressive in data-constrained settings},
  author={Prabhudesai, Mihir and Wu, Mengning and Zadeh, Amir and Fragkiadaki, Katerina and Pathak, Deepak},
  journal={Advances in Neural Information Processing Systems},
  volume={38},
  pages={10581--10606},
  year={2026}
}

@article{ni2025diffusion,
  title={Diffusion language models are super data learners},
  author={Ni, Jinjie and Liu, Qian and Dou, Longxu and Du, Chao and Wang, Zili and Yan, Hang and Pang, Tianyu and Shieh, Michael Qizhe},
  journal={arXiv preprint arXiv:2511.03276},
  year={2025}
}

@article{kaplan2020scaling,
  title={Scaling laws for neural language models},
  author={Kaplan, Jared and McCandlish, Sam and Henighan, Tom and Brown, Tom B and Chess, Benjamin and Child, Rewon and Gray, Scott and Radford, Alec and Wu, Jeffrey and Amodei, Dario},
  journal={arXiv preprint arXiv:2001.08361},
  year={2020}
}

@article{hoffmann2022empirical,
  title={An empirical analysis of compute-optimal large language model training},
  author={Hoffmann, Jordan and Borgeaud, Sebastian and Mensch, Arthur and Buchatskaya, Elena and Cai, Trevor and Rutherford, Eliza and de Las Casas, Diego and Hendricks, Lisa Anne and Welbl, Johannes and Clark, Aidan and others},
  journal={Advances in neural information processing systems},
  volume={35},
  pages={30016--30030},
  year={2022}
}

@article{touvron2023llama,
  title={Llama 2: Open foundation and fine-tuned chat models},
  author={Touvron, Hugo and Martin, Louis and Stone, Kevin and Albert, Peter and Almahairi, Amjad and Babaei, Yasmine and Bashlykov, Nikolay and Batra, Soumya and Bhargava, Prajjwal and Bhosale, Shruti and others},
  journal={arXiv preprint arXiv:2307.09288},
  year={2023}
}

@article{schwethelm2026much,
  title={How much is one recurrence worth? iso-depth scaling laws for looped language models},
  author={Schwethelm, Kristian and Rueckert, Daniel and Kaissis, Georgios},
  journal={arXiv preprint arXiv:2604.21106},
  year={2026}
}

@inproceedings{saunshi2025reasoning,
  title={Reasoning with latent thoughts: On the power of looped transformers},
  author={Saunshi, Nikunj and Dikkala, Nishanth and Li, Zhiyuan and Kumar, Sanjiv and J Reddi, Sashank},
  booktitle={International Conference on Learning Representations},
  volume={2025},
  pages={14855--14881},
  year={2025}
}

@article{merity2017regularizing,
  title={Regularizing and optimizing LSTM language models},
  author={Merity, Stephen and Keskar, Nitish Shirish and Socher, Richard},
  journal={arXiv preprint arXiv:1708.02182},
  year={2017}
}

@article{gal2016theoretically,
  title={A theoretically grounded application of dropout in recurrent neural networks},
  author={Gal, Yarin and Ghahramani, Zoubin},
  journal={Advances in neural information processing systems},
  volume={29},
  year={2016}
}

@article{zaremba2014recurrent,
  title={Recurrent neural network regularization},
  author={Zaremba, Wojciech and Sutskever, Ilya and Vinyals, Oriol},
  journal={arXiv preprint arXiv:1409.2329},
  year={2014}
}

@inproceedings{maini2024rephrasing,
  title={Rephrasing the web: A recipe for compute and data-efficient language modeling},
  author={Maini, Pratyush and Seto, Skyler and Bai, Richard and Grangier, David and Zhang, Yizhe and Jaitly, Navdeep},
  booktitle={Proceedings of the 62nd Annual Meeting of the Association for Computational Linguistics (Volume 1: Long Papers)},
  pages={14044--14072},
  year={2024}
}

@inproceedings{he2016deep,
  title={Deep residual learning for image recognition},
  author={He, Kaiming and Zhang, Xiangyu and Ren, Shaoqing and Sun, Jian},
  booktitle={Proceedings of the IEEE conference on computer vision and pattern recognition},
  pages={770--778},
  year={2016}
}

@inproceedings{zhu2025hyper,
  title={Hyper-connections},
  author={Zhu, Defa and Huang, Hongzhi and Huang, Zihao and Zeng, Yutao and Mao, Yunyao and Wu, Banggu and Min, Qiyang and Zhou, Xun},
  booktitle={International Conference on Learning Representations},
  volume={2025},
  pages={97183--97219},
  year={2025}
}
\bibliographystyle{icml2026}

\clearpage
\appendix

\section{Experimental details}
\label{app:setup}

\subsection{Decoder block}
\label{app:block}

On a residual stream \(x \in \mathbb{R}^{T \times d}\), the node block is
\begin{equation}
\begin{aligned}
y &= x + \mathrm{Attn}(\mathrm{RMSNorm}(x)), \\
g(x) &= y + \mathrm{FFN}(\mathrm{RMSNorm}(y)).
\end{aligned}
\label{eq:block}
\end{equation}
Attention covers the full sequence. Rotary embeddings are applied to queries and keys \cite{su2024roformer}, with \(\theta = 10^{4}\). The feed-forward FFN is a bias-free SwiGLU \cite{shazeer2020glu}, and it is the map used by an edge in Equation~\eqref{eq:edge}. Every normalization is an RMSNorm with a learned scale \cite{zhang2019rmsnorm}. Position information enters only through the rotary embeddings. The token embedding and the output projection are untied. There is no QK-norm. Where \cref{tab:dense-cd} lists fewer key-value heads than query heads, keys and values are shared across query heads \cite{ainslie2023gqa}.

\subsection{Model sizes}
\label{app:sizes}

\cref{tab:dense-cd} is the sequential baseline. Depth, hidden width, and head count follow \cite{kim2026pre}. Each size uses the block in Section~\ref{app:block}, with SwiGLU hidden width \(3.5d\). S and M use multi-head attention. L and XL use grouped-query attention. The search that selected these shapes is in Section~\ref{app:cd}. The XL row is the seed-0 run used throughout. The search log for that same recipe scores \(3.9348\).

\begin{strip}
  \centering
  \captionof{table}{Sequential baseline on 30M unique tokens. Validation cross-entropy is the final value after the cosine reaches zero. Batch size is \(65{,}536\) tokens at every size.}
  \label{tab:dense-cd}
  \vspace{2pt}
  \begin{small}
    \begin{tabular}{lrrrrrrrrr}
      \toprule
      Size & Layers & \(d\) & Heads & FF & Params & Ep. & lr\(\times\) & WD & Val \\
      \midrule
      S  &  6 &  512 &  8 / 8 & 1792 & 74M  & 16 & 0.25 & 1.0 & 4.0845 \\
      M  & 12 &  768 & 12 / 12 & 2688 & 180M &  8 & 0.25 & 1.0 & 3.9920 \\
      L  & 24 & 1024 & 16 / 8 & 3584 & 443M &  8 & 0.25 & 1.6 & 3.9479 \\
      XL & 16 & 2048 & 16 / 8 & 7168 & 1.11B &  4 & 0.15 & 1.0 & 3.9338 \\
      \bottomrule
    \end{tabular}
  \end{small}
\end{strip}

\cref{tab:arch} is the graph in the main comparison. Node and edge weights are distinct across the graph and tied across the eight cycles.

\begin{table}[H]
  \caption{GLT used in the main comparison.}
  \label{tab:arch}
  \begin{center}
    \begin{small}
      \begin{tabular}{lcc}
        \toprule
        & Node & Edge \\
        \midrule
        Count & 7 & 49 \\
        Stream width & 2048 & 2048 \\
        Attention heads & 16 / 8 & --- \\
        Head dimension & 128 & --- \\
        SwiGLU width & 7168 & 1472 \\
        \bottomrule
      \end{tabular}
    \end{small}
  \end{center}
\end{table}

\subsection{Optimizer}
\label{app:optim}

Attention and SwiGLU matrices are updated with Muon \cite{liu2025muon} at base learning rate \(0.08\). The token embedding and the output projection use AdamW at base learning rates \(0.3\) and \(0.004\). On the 1.05B GLT these three groups use weight decay \(1.6\). Every base rate is multiplied by the tuned multiplier, \(0.25\) for that run. The gates \(\lambda^{\mathrm{skip}}\) and \(\lambda^{\mathrm{emb}}\) use AdamW at base rate \(0.5\), with the same multiplier and with weight decay \(0\). The queries \(q_i\) use that AdamW rate with weight decay \(1.0\). RMSNorm scales, including the key norm in Equation~\eqref{eq:attnres}, use one hundredth of the scalar rate and weight decay \(0\). AdamW uses \(\beta = (0.8, 0.95)\) and \(\varepsilon = 10^{-10}\). The schedule is a linear warmup over the first \(1\%\) of steps and a cosine decay to zero. The 1.05B GLT uses 8 epochs and a global batch of \(65{,}536\) tokens. The sequential baseline uses the same optimizer and the hyperparameters in \cref{tab:dense-cd}, with matrix, embedding, and unembedding weight decay equal to the tuned value in that table.

\subsection{Coordinate descent}
\label{app:cd}

At each size of the sequential baseline the search moves one axis at a time, on the grid in \cref{tab:grid}. A setting is kept when none of its axis neighbors has a lower final validation loss. This is the coordinate descent of \citet{kim2026pre}.

\begin{table}[H]
  \caption{Coordinate-descent grid. One axis moves at a time.}
  \label{tab:grid}
  \begin{center}
    \begin{small}
      \begin{tabular}{ll}
        \toprule
        Axis & Values \\
        \midrule
        Learning-rate multiplier & 0.1, 0.15, 0.25, 0.35, 0.5, 0.7 \\
        Epochs & 1, 2, 4, 8, 16, 32, 64 \\
        Weight decay & 0, 0.1, 0.25, 0.5, 1.0, 1.6, 3.2, 6.4 \\
        Batch, tokens & 32{,}768, 65{,}536, 131{,}072, 262{,}144 \\
        \bottomrule
      \end{tabular}
    \end{small}
  \end{center}
\end{table}
The four searches are independent, 90 runs in total, all at seed 0. Batch size \(65{,}536\) is kept at every size, and the kept epoch count falls as the model grows (\cref{tab:dense-cd}).

The same rule is applied to GLT with the architecture frozen and the batch held at \(65{,}536\). Width follows the sequential baseline, with \(N\) growing from 4 to 7 so that the parameter caps match. Only the learning-rate multiplier, the epoch count, and the weight decay move, on the same grids. The recurrent-depth baseline in Section~\ref{app:huginn} is searched on those same three axes, with the same frozen batch. \cref{tab:fig2} lists every point in \cref{fig:scaling}.

\begin{table}[H]
  \caption{Points in \cref{fig:scaling}. The batch is \(65{,}536\) tokens. Epochs, the learning-rate multiplier, and the weight decay are the values kept by coordinate descent.}
  \label{tab:fig2}
  \begin{center}
    \begin{small}
      \begin{tabular}{lrrrrr}
        \toprule
        Model & Params & Ep. & lr\(\times\) & WD & Val \\
        \midrule
        Sequential & 74M & 16 & 0.25 & 1.0 & 4.0845 \\
        Sequential & 180M & 8 & 0.25 & 1.0 & 3.9920 \\
        Sequential & 443M & 8 & 0.25 & 1.6 & 3.9479 \\
        Sequential & 1.11B & 4 & 0.15 & 1.0 & 3.9338 \\
        GLT & 74M & 16 & 0.25 & 1.0 & 3.9355 \\
        GLT & 180M & 16 & 0.25 & 1.6 & 3.8526 \\
        GLT & 443M & 8 & 0.15 & 1.6 & 3.8026 \\
        GLT & 1.05B & 8 & 0.25 & 1.6 & 3.7782 \\
        Recurrent depth & 74M & 32 & 0.15 & 1.6 & 4.0150 \\
        Recurrent depth & 180M & 16 & 0.15 & 1.6 & 3.9119 \\
        Recurrent depth & 443M & 16 & 0.1 & 1.6 & 3.8736 \\
        Recurrent depth & 1.11B & 8 & 0.1 & 1.6 & 3.8600 \\
        \bottomrule
      \end{tabular}
    \end{small}
  \end{center}
\end{table}

\subsection{Recurrent-depth baseline}
\label{app:huginn}

The triangles in \cref{fig:scaling} are recurrent-depth models at each cap on the ladder \cite{geiping2025scaling}. Geiping et al.\ split a decoder into three groups. A prelude \(P\) embeds the input tokens into a latent sequence \(e\). A shared core \(R\) is then applied for \(r\) recurrences. Each recurrence reads the previous latent state together with \(e\) and writes the next state. A coda \(C\) reads the last state and produces the next-token distribution. They summarize a model by the triplet \((l_P, l_R, l_C)\). Their large model uses \((2, 4, 2)\) at width 5280, so eight unique blocks unroll, at a mean recurrence of 32, to an effective depth of \(2 + 4 \times 32 + 2 = 132\). The prelude and the coda stay fixed while the core is the part that repeats. They motivate the split from the observation that the first and last layers of a standard transformer differ from the middle layers, which are comparatively interchangeable.

The injection is the one they adopt at scale. A bias-free adapter \(A: \mathbb{R}^{2d} \to \mathbb{R}^{d}\) maps the concatenation of the current state and \(e\) back to width \(d\), and that vector enters the core. They find that adding \(e\) to the state works at small width, and that concatenation is stronger once the model is large. They also find that \(e\) has to enter every recurrence. If the embedded input is available only as the initial state, the iteration depends on its boundary condition and does not stay stable. The initial state \(s_0\) is drawn from a truncated normal of standard deviation \(\sqrt{2/5}\), cut at three standard deviations. That is the variance they use for \(s_0\), chosen to match an initialization whose hidden-state variance is \(2/(5d)\). The adapter is initialized from \(\mathcal{N}(0, (2d)^{-1/2})\).

\cref{tab:huginn-arch} is the shape trained at each cap. Width is \(512\), \(768\), \(1280\), and \(2048\), and the stored blocks are split into prelude, core, and coda. Prelude and coda feed-forwards use hidden width \(3.5d\). The core feed-forwards are widened until the unique count, including the adapter, fills the cap. Query and key-value heads are \(4/2\), \(6/3\), \(10/5\), and \(16/8\), with head dimension \(128\). One forward applies the core twelve times, for \(14\), \(38\), \(64\), and \(103\) block applications.

\begin{table}[H]
  \caption{Recurrent-depth baselines. Head dimension is \(128\). Prelude and coda feed-forwards use hidden width \(3.5d\). The core is applied 12 times at every size.}
  \label{tab:huginn-arch}
  \begin{center}
    \begin{small}
      \begin{tabular}{lrrrr}
        \toprule
        Size & \(d\) & \((l_P, l_R, l_C)\) & Core FF & Params \\
        \midrule
        S  &  512 & \((1, 1, 1)\) &  9388 & 74.3M \\
        M  &  768 & \((1, 3, 1)\) & 11606 & 179.9M \\
        L  & 1280 & \((2, 5, 2)\) & 10295 & 442.8M \\
        XL & 2048 & \((4, 8, 3)\) &  8149 & 1.112B \\
        \bottomrule
      \end{tabular}
    \end{small}
  \end{center}
\end{table}

Each block is the pre-norm Llama block in Equation~\eqref{eq:block}, the same block used by the sequential baseline and by GLT. Geiping et al.\ use a sandwich block inside every group: a normalization after the attention residual and another after the feed-forward residual. They report that this sandwich is required to train the recurrence at their scale, after a pre-norm run learned to ignore the incoming state. Their block also uses biases on the queries and keys, rotary base \(50{,}000\), a learned scale on the token embedding, and a tied output matrix. This run uses rotary base \(10^{4}\), bias-free queries and keys, an unscaled token embedding, and an untied output matrix, as in Section~\ref{app:block}.

Geiping et al.\ rescale the core output with an RMSNorm at the end of every recurrence, and the coda normalizes once more before the tied output matrix. This run applies the model's final RMSNorm to the state after the last recurrence, runs the coda blocks, and applies that same RMSNorm again inside the untied readout.

Geiping et al.\ sample \(r\) from a log-normal Poisson distribution, with a heavy tail above the target mean, and they backpropagate through only the last \(k = 8\) iterations. The prelude still receives a gradient on every step, because \(e\) is injected into each recurrence. This run uses one fixed \(r\) in training and at evaluation, and it backpropagates through every iteration.

Linear FLOPs count each matrix multiply once per token and leave out the token embedding and the output matrix, the same accounting used for GLT. Under that count, \(r = 11\) is the integer recurrence closest to one forward of the size-L GLT at eight cycles. Every size uses \(r = 12\), one recurrence more than that match, at train time and at evaluation.

The optimizer and the cosine schedule are those in Section~\ref{app:optim}. The architecture and \(r\) stay fixed. Coordinate descent moves the learning-rate multiplier, the epoch count, and the weight decay on the grids in \cref{tab:grid}, with the batch held at \(65{,}536\). The kept runs finish at validation loss \(4.0150\) (74M, multiplier \(0.15\), 32 epochs, weight decay \(1.6\)), \(3.9119\) (180M, multiplier \(0.15\), 16 epochs, weight decay \(1.6\)), \(3.8736\) (443M, multiplier \(0.1\), 16 epochs, weight decay \(1.6\)), and \(3.8600\) (1.11B, multiplier \(0.1\), 8 epochs, weight decay \(1.6\)).

\subsection{Sequential baseline seeds}
\label{app:seeds}

\cref{tab:seeds} repeats the XL sequential baseline at fixed hyperparameters and changes only the seed. The sample standard deviation uses \(n - 1\). Seed 0 sits \(0.0004\) below the mean, so using it as the origin of \(\Delta\) does not move the comparisons in the main text.

\begin{table}[H]
  \caption{Five seeds of the 4-epoch XL sequential baseline. Shape and hyperparameters are fixed.}
  \label{tab:seeds}
  \begin{center}
    \begin{small}
      \begin{tabular}{lrrr}
        \toprule
        Seed & Val & Train & Gap \\
        \midrule
        0 & 3.9338 & 2.928 & 1.006 \\
        1 & 3.9352 & 2.908 & 1.027 \\
        2 & 3.9353 & 2.920 & 1.016 \\
        3 & 3.9336 & 2.921 & 1.012 \\
        4 & 3.9331 & 2.908 & 1.025 \\
        \midrule
        Mean & 3.9342 & 2.917 & 1.017 \\
        \(\sigma\) & 0.0010 & --- & --- \\
        \bottomrule
      \end{tabular}
    \end{small}
  \end{center}
\end{table}

\section{Additional results}
\label{app:additional}

Many ablations and ideas we tried during the experimental phase did not make it into the main paper. To support future research, we report them in this section. 





\subsection{Per-cycle weights}
\label{app:percyc}

GLT (and recurrent-depth architectures in general) uses one set of weights on every cycle. 
In this set of ablations we challenge this assumption: Perhaps allowing a small amount of 
unique parameters per cycle will help retain some of the advantages of a FLOPs-matched 
baseline with no looping. GLT reuses one set of node weights on every cycle. \cref{tab:percyc} gives the cycle index a small set of its own parameters, on the seven-node attention-residual model at 4 epochs and multiplier \(0.18\). The node block stays tied. The first row is that model with no cycle-specific parameters.

A per-cycle query replaces the shared query \(q_i\) with a query \(q_i^{(c)}\) on cycle \(c\). The score is otherwise Equation~\eqref{eq:attnres}. Every query starts at zero, so each cycle begins as a uniform mix over the messages on hand. The row ties the shared query.

Two ways of indexing the cycle are used below. Visit-binary keeps two slots: cycle 0 reads the first, and every later cycle reads the second. Identity on cycle 0 leaves cycle 0 as the shared forward and gives each later cycle its own slot.

Cycle FiLM applies a learned scale and shift to the mixed input, before the node and at every node,
\begin{equation*}
x \leftarrow x \odot (1 + \gamma_s) + \beta_s,
\end{equation*}
with \(\gamma_s, \beta_s \in \mathbb{R}^{d}\) for the slot \(s\) of the current cycle. Both start at zero, so the map is the identity at initialization. The visit-binary row uses two pairs. The identity-on-cycle-0 row leaves the first cycle unscaled and gives each later cycle its own pair.

A cycle LoRA adds a low-rank residual of that same input onto the node output,
\begin{equation*}
y = g_i(x) + \frac{\sigma}{r}\, B_s A_s x,
\end{equation*}
where \(A_s \in \mathbb{R}^{r \times d}\), \(B_s \in \mathbb{R}^{d \times r}\), and \(\sigma\) is one learned scalar. \(B_s\) and \(\sigma\) start at zero, so the residual starts at zero and the forward matches the shared node. The factors are shared across nodes. The MLP rank-16 row gives every cycle its own factors. The MLP rank-32 visit-binary row uses one pair on the first cycle and one pair on every later cycle. The attention rank-32 row leaves the first cycle untouched and gives each later cycle its own factors. In the forward the MLP and attention rows are this same residual. The lowest of the three is \(0.004\) below the shared weights.

\begin{table}[H]
  \caption{Cycle-specific parameters on the seven-node attention-residual model, 4 epochs, multiplier \(0.18\). The first row shares every weight across cycles.}
  \label{tab:percyc}
  \begin{center}
    \begin{small}
      \begin{tabular}{lr}
        \toprule
        Cycle parameters & Val \\
        \midrule
        Shared across cycles & 3.8005 \\
        Per-cycle query & 3.8018 \\
        FiLM, visit-binary & 3.8004 \\
        FiLM, identity on cycle 0 & 3.8069 \\
        LoRA, MLP rank 16 & 3.8005 \\
        LoRA, MLP rank 32, visit-binary & 3.7968 \\
        LoRA, attention rank 32, identity on cycle 0 & 3.7974 \\
        \bottomrule
      \end{tabular}
    \end{small}
  \end{center}
\end{table}

Ultimately, we do not find that per-cycle weights have any nontrivial gains compared to the fully shared weights baseline. This is somewhat surprising, given that per-cycle weights should allow the model to be more expressive. However, it seems that in compute-abundant setting, where overfitting is the key challenge, per-cycle weights only lead to further memorization. This is yet another case where our intuitions for compute-optimal architectures do not apply to the data-optimal setting.

\finding{A separate query per cycle ties the shared query. The lowest cycle-LoRA is \(0.004\) below the shared weights.}
  {One set of weights across cycles.}

\subsection{Consistency penalty}
\label{app:consist}

This is an unlikely idea we discovered with the help of Grok 4.6. The training forward visits the nodes in order \(1,\ldots,N\). On a cycle, a node reads messages written earlier in that cycle. Cross-entropy is computed on the logits \(z\) of that forward, and evaluation uses the same order.

The penalty runs a second forward of the same weights on the same tokens. In the Jacobi forward every node reads the states stored at the end of the previous cycle, and the nodes write only after that read. That stored state is the frozen snapshot. The added term is
\begin{equation*}
\lambda \,\|z - z_{\mathrm{alt}}\|^2,
\end{equation*}
with \(\lambda = 0.1\) in \cref{tab:consist}. Both forwards are differentiated, so the gradient reaches the training order and the Jacobi order. The second forward doubles the training compute.

Each row in the table is one parent with and without that Jacobi penalty. Additionally, raising \(\lambda\) from \(0.1\) to \(0.3\) on the four-epoch softmax finishes at \(3.8082\), a tie with \(3.8092\). A reverse second pass, in order \(N,\ldots,1\) and at the same weight \(0.1\), finishes at \(3.8150\) on that parent. That ties the run with no penalty and sits \(0.006\) above the Jacobi run.

\begin{table}[H]
  \caption{Jacobi consistency at weight \(0.1\). Each row is one parent, with and without the second pass.}
  \label{tab:consist}
  \begin{center}
    \begin{small}
      \begin{tabular}{lrr}
        \toprule
        Parent & Without & With \\
        \midrule
        Six nodes, \(C{=}2\), mean readout & 3.8805 & 3.8675 \\
        Softmax, 4 epochs & 3.8139 & 3.8092 \\
        Softmax, 8 epochs, WD \(2.0\) & 3.7833 & 3.7685 \\
        \bottomrule
      \end{tabular}
    \end{small}
  \end{center}
\end{table}

Given that this method is tangential to GLT's core idea, we did not investigate this further. However, it would be interesting to investigate if this method holds up under other empirical settings and to understand why this seems to work. It is possible that the consistency penalty serves as a regularizer, since the same weights must produce similar logits under a second traversal, and that agreement limits how tightly the prediction can depend on one visit order. We do not include the consistency penalty in our main GLT experiments because it doubles the training compute cost, and is beyond our compute budget for this project.

\finding{A Jacobi consistency penalty lowers validation loss by about \(0.01\) to \(0.015\) on the softmax mixer. The second pass doubles the forward.}
  {No consistency penalty.}

\subsection{Dynamic visit order}
\label{app:order}

A long-standing prior for Transformers is that the order of each decoder block is fixed for every forward pass. This makes sense in the compute-optimal regime where any kind of shuffling in visit order will lead to slower convergence (even if val loss ultimately improves). Similarly, for recurrent-depth Transformers, each cycle visits the blocks in the same order. However, it is possible that some sort of dynamic visit order can serve as an effective regularizer in a compute-abundant setting to reduce memorization, akin to GLT's connection from every block to every other block. This set of experiments investigates this direction.

\cref{tab:order} replaces the fixed order \(1,\ldots,N\) on the six-node, \(C = 2\) graph with mean readout. The fixed row visits the nodes in that order on every cycle, and a node reads messages written earlier in the same cycle.

Soft firing keeps an \(N \times N\) logit matrix \(F\), with the diagonal initialized at \(8\), so slot \(t\) starts on node \(t\). At that slot every node is run, and the state of node \(i\) is replaced by
\begin{equation*}
(1 - p_i)\, h_i + p_i\, g_i(u_i), \qquad p = \operatorname{softmax}(F_t).
\end{equation*}
The edges write the blended states. Each slot runs all \(N\) nodes, so the node compute is about \(N\) times one ordered cycle. On the last-node parent the same rule is \(0.012\) below that parent. It was not run on the seven-node model.

Two Hamiltonians are a catalog of two paths that share a prefix of length \(2\) and a suffix of length \(2\). On six nodes the paths are \(1,2,3,4,5,6\) and \(1,2,4,3,5,6\). After the prefix, a linear map scores the hidden state and a hard choice picks one path. The map starts at zero, and the bias on the first path is \(+4\), so the choice starts as the fixed order. The chosen node's output is multiplied by the softmax probability of that path, which carries the gradient. One row chooses once per sequence, from that sequence's first token, and attention at a node runs only over the tokens currently there. One row lets each token score its own state under that same attention. The packed row uses the same per-token choice and shares keys and values across tokens.

A random order draws one permutation for the batch on every forward and uses it on both cycles. There is no learned score.

A walk gives each node a linear map from its output to \(N\) scores. The weights start at zero, and the bias of node \(i\) is \(+4\) on node \(i+1\), so the walk starts as \(1,\ldots,N\). Training adds Gumbel noise and takes the argmax. The chosen node's output is multiplied by the softmax probability of that index. The unique walk forbids a repeat inside the cycle and starts each cycle at node \(1\). Breadth-first lets that first node commit the order of the remaining nodes for the rest of the cycle, and the next cycle starts at the first of those nodes. The greedy walk with repeats may return to a node, for \(N \times C\) visits. The packed unique walk gives each token its own path and shares keys and values. The batch rows share one path across the batch. The sequence row shares one path within a sequence.

The breadth-first and greedy rows pooled every token when scoring the next node. The hidden state at position \(t\) depends on tokens \(0,\ldots,t\), so that pool could see future tokens. Those runs were not repeated after the pool was restricted to the first token. The two-Hamiltonian rows, the random order, soft firing, and the packed unique walk score one position: the first token of a sequence, or each token's own state.

\begin{table}[H]
  \caption{Dynamic visit order on the six-node, \(C = 2\), mean-readout parent. Rows marked full-seq pooled every token when choosing the next node.}
  \label{tab:order}
  \begin{center}
    \begin{small}
      \setlength{\tabcolsep}{4pt}
      \begin{tabular}{llr}
        \toprule
        Order & Grain & Val \\
        \midrule
        Fixed \(1,\ldots,N\) & --- & 3.8805 \\
        Soft firing & --- & 3.8725 \\
        Two Hamiltonians & per sequence & 3.8745 \\
        Two Hamiltonians & per token & 3.8802 \\
        Two Hamiltonians, packed & per token & 3.9508 \\
        Random Hamiltonian & per batch & 3.9401 \\
        Packed unique walk & per token & 4.0445 \\
        BFS walk & per batch, full-seq & 3.8804 \\
        Greedy, repeats allowed & per batch, full-seq & 3.9638 \\
        Greedy, no repeats & per batch, full-seq & 3.8942 \\
        Greedy, no repeats & per sequence, full-seq & 3.9084 \\
        \bottomrule
      \end{tabular}
    \end{small}
  \end{center}
\end{table}

Soft firing is \(0.008\) below the fixed order and multiplies the node compute by about \(N\). Two paths help by \(0.006\) when the sequence shares one path, and they tie when each token chooses. However, these gains are not significant enough to justify their added complexity (and strain on our compute budget). This idea sounds promising in theory but runs into several difficult implementation challenges. For one, each batch or sequence, on aggregate, is similar to any other batch or sequence. Thus, we suspect that per batch and per sequence paths do not provide any additional signal. Per token paths sound more promising, but compact attention causes a given token to only be able to attend other tokens split into the same path, rather than all prior tokens in the sequence. If the method does not succumb to training instability, we often find that the batches/sequences/tokens of many runs collapse into one path, thus defeating the purpose of dynamic visit orders.

\finding{The dynamic visit order methods were, at best, trivially better than fixed visit order.}
  {A fixed order.}

\subsection{Edge moving average}
\label{app:ema}

In GLT, a directed edge keeps one message, the latest write. The next write from that node replaces it, so a later cycle sees only the newest message. This is the natural rule for one sweep: each node reads what has just been written. It is possible that the overwritten messages still carry useful state, especially once the graph runs for several cycles, and that a slow average of them would give the mixer a longer history. This set of experiments keeps that history as a second value on the same edge.

\cref{tab:ema} adds that second value. On an overwrite, if the edge has no average yet, the average is set to the message being replaced. Later overwrites use
\begin{equation*}
e \leftarrow \beta e + (1 - \beta)\, m,
\end{equation*}
where \(m\) is the message about to be replaced, and the latest slot then takes the new write. These runs use the scalar mixer. It adds \(\lambda^{\mathrm{ema}}_{ji} e_{ji}\) beside the latest message. The coefficient is one scalar per directed edge and starts at \(0\), so the average is unused at the start of training.

At two cycles an edge is overwritten once, so the average is a copy of the first message and \(\beta\) is unused. That row is the six-node last-node model, logged with \(\beta = 0.9\). At four and eight cycles later overwrites do blend, and those runs use \(\beta = 0.8\). After the overwrites of four cycles the stored average still puts weight \(0.64\) on the first message. At eight cycles that weight is \(0.8^{6} \approx 0.26\). The four-cycle row is the six-node last-node model. The eight-cycle row is the seven-node mean-readout model with feed-forward edges.

\begin{table}[H]
  \caption{Edge moving average. Each row names the model it was added to.}
  \label{tab:ema}
  \begin{center}
    \begin{small}
      \begin{tabular}{lrr}
        \toprule
        Parent & Val & Without \\
        \midrule
        Six nodes, \(C{=}2\), decay \(0.9\) & 3.9042 & 3.9015 \\
        Six nodes, \(C{=}4\), decay \(0.8\) & 3.8576 & 3.8601 \\
        Seven nodes, decay \(0.8\) & 3.8208 & 3.8169 \\
        \bottomrule
      \end{tabular}
    \end{small}
  \end{center}
\end{table}

Ultimately, we do not find that the extra stream helps. This is somewhat surprising, since its coefficient starts at zero and the mixer can leave it unused. At two cycles the run is \(0.003\) above its parent. At four cycles, the first setting in which later overwrites blend, the run ties. On the seven-node model it is \(0.004\) above. The stored average also stays weighted toward the earliest write, so even at eight cycles it remains a slow copy of the first messages. We keep the latest message only.

\finding{At two cycles the moving average is \(0.003\) above its parent. At four cycles it ties. On the seven-node model it is \(0.004\) above its parent.}
  {The latest message only.}

\subsection{Parameters released at halfway}
\label{app:thaw}

GLT trains every node and every edge from the first step. The edge blocks start as the identity, and they leave that initialization as soon as training begins. In this regime the graph has a large number of unique parameters for the number of tokens, so it is possible that holding part of the graph at a simpler function for the first half of training would limit how tightly the model can fit the data, and that releasing it later would still leave time to use the extra capacity. Note that these experiments were done before \citet{chen2026model} was published; consider consulting that work for a more comprehensive study on model growth (albeit for a different architecture and setting). This set of experiments freezes or ties part of the six-node, \(C = 2\), mean-readout graph until halfway, then releases it. At release, we rebuild the optimizer, thereby clearing the moments for all parameters.

Frozen edges stay at their initialization until halfway. Each edge block's output projections start at zero, so the message equals the sender's state, and those parameters receive no gradient. Frozen nodes do the same for nodes \(3,\ldots,N\). Their output projections are set to zero and frozen, while nodes \(1\) and \(2\) train from the start.

A shared edge uses one block on every pair. At halfway that block is copied once per pair. The copies match, so the logits are unchanged, and each pair then has its own block. Half-tied weights share node \(i\) with node \(i + N/2\), and share the edge \((s, d)\) with \((s + N/2,\, d + N/2)\). On six nodes that is three node blocks. The mix coefficients stay unique. At halfway every shared node and every shared edge is copied into its own parameters, and the logits match at the copy.

\begin{table}[H]
  \caption{Parameters held fixed for the first half of training. The parent is the six-node mean readout at \(3.8805\).}
  \label{tab:thaw}
  \begin{center}
    \begin{small}
      \begin{tabular}{lr}
        \toprule
        Schedule & Val \\
        \midrule
        Frozen edges & 3.9116 \\
        Frozen later nodes & 3.9259 \\
        One shared edge, then unique & 3.8895 \\
        Half-tied, then unique & 3.8952 \\
        \bottomrule
      \end{tabular}
    \end{small}
  \end{center}
\end{table}

Ultimately, we do not find that delaying part of the graph helps. Every schedule finishes above the parent, and the smallest gap is \(0.009\). The first half of training uses a weaker function, whether the edges stay at the identity, the later nodes stay at zero, or several pairs share one block. At the release the optimizer is rebuilt, so the parameters that had been learning lose their moments, and the newly released parameters have half of the run left.

\finding{Holding edges, later nodes, or a tied subset fixed for the first half of training raises validation loss. The smallest gap is \(0.009\).}
  {Every parameter from the start.}

\end{document}